\documentclass{article}
\PassOptionsToPackage{numbers,compress,sort}{natbib}
\usepackage[preprint]{neurips_2026}

\usepackage[utf8]{inputenc}
\usepackage[T1]{fontenc}

\usepackage[colorlinks=true,linkcolor=blue!50!black,citecolor=blue!50!black,urlcolor=blue!50!black]{hyperref}
\usepackage{placeins}
\usepackage{url}
\usepackage{booktabs}
\usepackage{amsfonts,amsmath,amssymb}
\usepackage{microtype}
\usepackage{graphicx}
\usepackage{xcolor}
\usepackage{subcaption}
\usepackage{tikz}
\usetikzlibrary{arrows.meta,positioning,fit,calc}

\title{Chest X-ray Triage with Attention-Augmented DenseNet-121:\\ Separating Ranking Gains from Operating-Point Shifts}

\author{
  Alaa Mostafa\thanks{Equal contribution.} \quad
  Alikhan Nurkamal\footnotemark[1] \quad
  Bdour Babillie\footnotemark[1] \quad
  Sultan Alshehhi\footnotemark[1] \\
  Mohamed bin Zayed University of Artificial Intelligence, Abu Dhabi, UAE \\
  {\small\texttt{\{alaa.lashin, alikhan.nurkamal, bdour.babillie, sultan.alshehhi\}@mbzuai.ac.ae}}
}

\begin{document}

\maketitle

\begin{abstract}
Automated triage of chest radiographs must flag studies that need review without missing abnormal ones, a setting in which public labels are imbalanced and partly uncertain. We study a binary normal-versus-suspicious formulation on CheXpert and evaluate a DenseNet-121 backbone with convolutional block attention modules after each dense block, combined with contrast-limited adaptive histogram equalization, weighted binary cross-entropy or focal loss, stronger augmentation, and Mixup with CutMix. Across three training seeds, the attention-augmented models trained with focal loss raise sensitivity and F1-score over a plain DenseNet-121 baseline at the default decision threshold. A threshold-independent analysis shows that most of this gain comes from a shift of the operating point rather than from better ranking, since the area under the ROC curve changes only marginally, attention alone does not improve it, and balanced accuracy decreases as specificity falls. We further find that the validation and test splits differ in class balance, which weakens threshold-based model selection, and that Grad-CAM maps of the attention variants are not consistently better grounded in the thorax than those of the baseline. We discuss what these findings imply for evaluating triage models under label uncertainty.
\end{abstract}

\section{Introduction}

Chest radiography is the most frequently performed imaging examination for thoracic assessment because it is fast, cheap and widely available, yet its interpretation is difficult when findings are subtle or overlap with the ribs, the mediastinum and the cardiac silhouette. Deep learning systems trained on large public datasets now detect many thoracic findings, and used as decision support they can improve physician accuracy~\cite{wang2017chestxray8,irvin2019chexpert,anderson2024chestcad}. A practical entry point for such systems is triage, where the goal is to separate studies that need prompt review from those that do not, rather than to name every pathology.

Triage changes how a model should be judged. Missing an abnormal study is more costly than referring a normal one, the abnormal class is often the majority in hospital datasets, and public labels extracted from reports contain uncertainty that must be mapped to a class~\cite{irvin2019chexpert}. Under these conditions, threshold-dependent metrics such as accuracy, precision and F1-score are dominated by the majority class and by the chosen threshold~\cite{saito2015precision}, so an apparent improvement can reflect a different operating point of an equally good ranker. Attention modules are often added to convolutional networks for chest X-ray analysis to suppress background and emphasize relevant regions~\cite{woo2018cbam,li2024mbranet}, but their benefit is usually reported together with changes in the loss, the augmentation and the threshold, which makes it hard to tell which component is responsible.

We therefore formulate binary triage on CheXpert, in which any positive or uncertain finding marks a radiograph as suspicious, and compare a plain DenseNet-121 with four attention-augmented variants that add a convolutional block attention module (CBAM) after each dense block and then change one training component at a time~\cite{huang2017densely,woo2018cbam}. We separate threshold-free ranking quality from the operating point, examine the label distributions of the validation and test splits, and inspect Grad-CAM maps with the caveats that the saliency literature has established for chest radiographs~\cite{selvaraju2017gradcam,saporta2022benchmarking}. Our contributions are as follows.
\begin{itemize}
\item We provide a controlled comparison of five configurations for binary chest X-ray triage on CheXpert, trained with three seeds and evaluated on a large patient-level held-out split.
\item We show that the large sensitivity and F1 gains of the focal-loss variants come mainly from a shift of the operating point, whereas threshold-free ranking quality changes only marginally and attention alone does not improve it.
\item We identify a difference in class balance between the validation and test splits that affects threshold-based model selection, and we report expected error counts that make the triage trade-off explicit.
\item We report an inference-time analysis of the channel and spatial branches of CBAM with Grad-CAM, and we find that saliency does not consistently support the claim that attention improves anatomical grounding.
\end{itemize}
The remainder of the paper is organized as follows. Section~\ref{sec:related} reviews related work, Section~\ref{sec:method} describes the pipeline, Section~\ref{sec:experiments} reports the experiments, Section~\ref{sec:discussion} discusses the findings and limitations, and Section~\ref{sec:conclusion} concludes.

\section{Related Work}
\label{sec:related}

\paragraph{Chest X-ray classification.} Large public datasets made supervised chest X-ray classification practical, starting with ChestX-ray14 and followed by CheXpert and MIMIC-CXR, whose labels are extracted from radiology reports~\cite{wang2017chestxray8,irvin2019chexpert,johnson2019mimiccxr}. DenseNet-121 pretrained on ImageNet became a common backbone after CheXNet reported radiologist-level pneumonia detection, and later CheXpert models exploited the hierarchy between findings and the uncertainty labels to improve accuracy~\cite{rajpurkar2017chexnet,pham2019interpreting}. Vision-language foundation models now address broader interpretation tasks at a much higher computational cost~\cite{chen2024chexagent}.

\paragraph{Uncertainty labels.} CheXpert marks findings that a report describes as uncertain, and its authors compared ignoring these labels, mapping them to negative and mapping them to positive, the U-Ones policy~\cite{irvin2019chexpert}. Treating uncertainty as positive favours sensitivity, which suits screening, but it also changes the class balance and the meaning of the positive class, which matters for evaluation.

\paragraph{Attention in convolutional networks.} Squeeze-and-excitation blocks reweight channels with globally pooled statistics, and CBAM adds a spatial attention map after channel attention~\cite{hu2018senet,woo2018cbam}. Residual and multi-branch attention designs have been applied to thorax disease classification with reported gains in accuracy and localization~\cite{li2024mbranet}.

\paragraph{Imbalance, augmentation and evaluation.} Focal loss down-weights well-classified examples and is widely used under class imbalance, while weighted cross-entropy rescales the classes directly~\cite{lin2017focal}. Geometric and intensity augmentation, Mixup and CutMix regularize training and improve robustness~\cite{shorten2019survey,zhang2018mixup,yun2019cutmix}. Under strong imbalance, ROC-based and threshold-based metrics can disagree, and the choice of threshold drives precision, recall and F1-score~\cite{saito2015precision}.

\paragraph{Saliency and shortcuts.} Grad-CAM highlights the regions that most influence a prediction~\cite{selvaraju2017gradcam}, but visual inspection of saliency maps can be misleading because some attribution methods are insensitive to model parameters~\cite{adebayo2018sanity}, and on chest radiographs Grad-CAM localizes pathology worse than radiologists~\cite{saporta2022benchmarking}. Chest X-ray models can also rely on shortcuts such as markers and devices, fail on clinically important subgroups that aggregate metrics hide, and underdiagnose under-served populations~\cite{degrave2021shortcuts,oakdenrayner2020hidden,seyyedkalantari2021underdiagnosis}. These findings motivate the cautious reading of saliency in Section~\ref{sec:gradcam}.

\section{Method}
\label{sec:method}

\subsection{Overview}
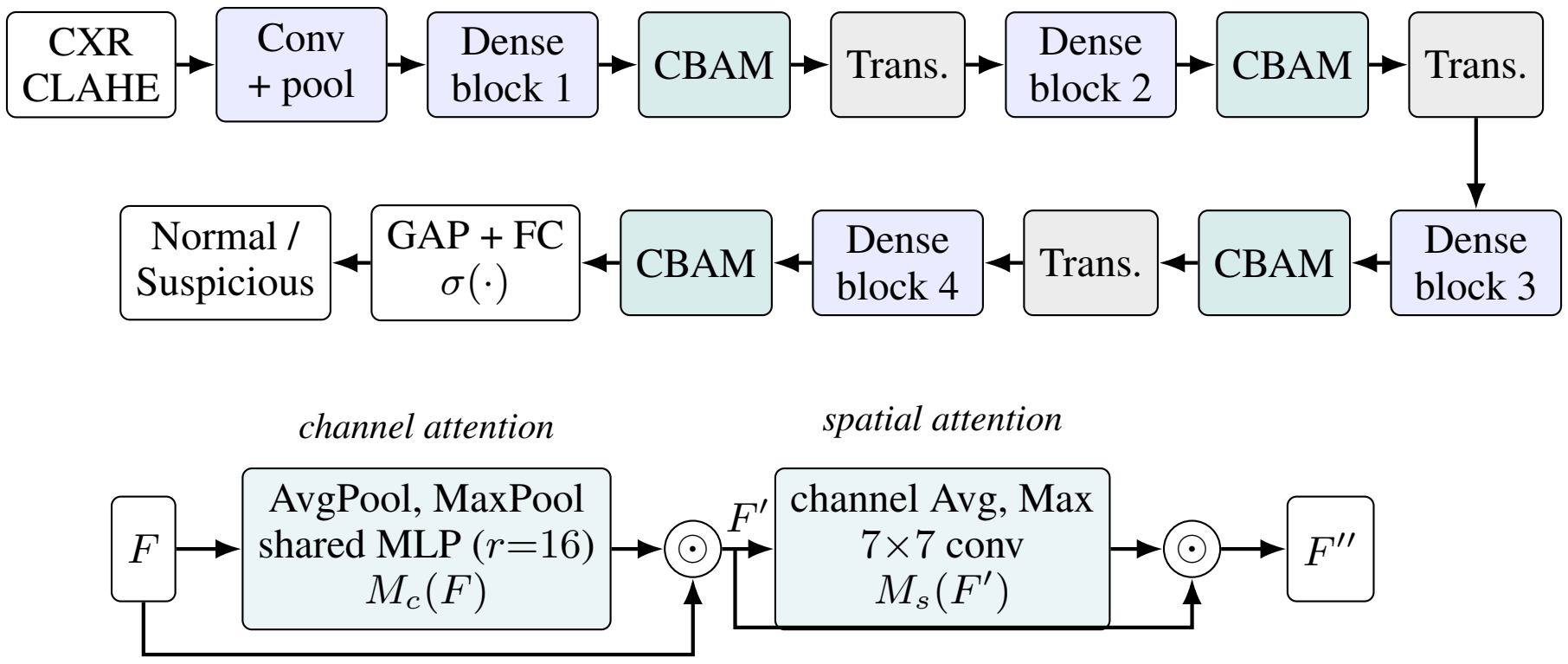
\begin{figure}[t]
\centering
\begin{tikzpicture}[
  font=\small,
  blk/.style={draw, rounded corners=2pt, minimum height=8mm, minimum width=13mm, align=center, fill=blue!8},
  cb/.style={draw, rounded corners=2pt, minimum height=8mm, minimum width=11mm, align=center, fill=teal!15},
  tr/.style={draw, rounded corners=2pt, minimum height=8mm, minimum width=9mm, align=center, fill=gray!15},
  io/.style={draw, rounded corners=2pt, minimum height=8mm, align=center, fill=white},
  arr/.style={-{Latex[length=2mm]}, thick},
  node distance=3mm
]
\node[io] (in) {CXR\\CLAHE};
\node[blk, right=of in] (stem) {Conv\\+ pool};
\node[blk, right=of stem] (d1) {Dense\\block 1};
\node[cb, right=of d1] (c1) {CBAM};
\node[tr, right=of c1] (t1) {Trans.};
\node[blk, right=of t1] (d2) {Dense\\block 2};
\node[cb, right=of d2] (c2) {CBAM};
\node[tr, right=of c2] (t2) {Trans.};
\node[blk, below=7mm of t2] (d3) {Dense\\block 3};
\node[cb, left=of d3] (c3) {CBAM};
\node[tr, left=of c3] (t3) {Trans.};
\node[blk, left=of t3] (d4) {Dense\\block 4};
\node[cb, left=of d4] (c4) {CBAM};
\node[io, left=of c4] (gap) {GAP + FC\\$\sigma(\cdot)$};
\node[io, left=of gap] (out) {Normal /\\Suspicious};
\draw[arr] (in) -- (stem); \draw[arr] (stem) -- (d1); \draw[arr] (d1) -- (c1); \draw[arr] (c1) -- (t1);
\draw[arr] (t1) -- (d2); \draw[arr] (d2) -- (c2); \draw[arr] (c2) -- (t2);
\draw[arr] (t2) -- (d3);
\draw[arr] (d3) -- (c3); \draw[arr] (c3) -- (t3); \draw[arr] (t3) -- (d4); \draw[arr] (d4) -- (c4); \draw[arr] (c4) -- (gap); \draw[arr] (gap) -- (out);
\begin{scope}[yshift=-37mm, xshift=4mm]
\node[io] (F) {$F$};
\node[draw, rounded corners=2pt, right=5mm of F, align=center, fill=teal!8] (ca) {AvgPool, MaxPool\\shared MLP ($r{=}16$)\\$M_c(F)$};
\node[circle, draw, inner sep=1pt, right=4mm of ca] (m1) {$\odot$};
\node[draw, rounded corners=2pt, right=4mm of m1, align=center, fill=teal!8] (sa) {channel Avg, Max\\$7{\times}7$ conv\\$M_s(F')$};
\node[circle, draw, inner sep=1pt, right=4mm of sa] (m2) {$\odot$};
\node[io, right=5mm of m2] (F2) {$F''$};
\draw[arr] (F) -- (ca); \draw[arr] (ca) -- (m1); \draw[arr] (m1) -- node[above]{$F'$} (sa); \draw[arr] (sa) -- (m2); \draw[arr] (m2) -- (F2);
\draw[arr] (F.south) -- ++(0,-4mm) -| (m1.south);
\draw[arr] ($(m1.east)+(1mm,0)$) -- ++(0,-6mm) -| (m2.south);
\node[above=1mm of ca, font=\footnotesize\itshape] {channel attention};
\node[above=1mm of sa, font=\footnotesize\itshape] {spatial attention};
\end{scope}
\end{tikzpicture}
\caption{Pipeline. Top: DenseNet-121 with a CBAM after each dense block and a single-logit classifier. Bottom: a CBAM applies channel attention and then spatial attention to the feature map.}
\label{fig:architecture}
\end{figure}

The pipeline has four parts (Fig.~\ref{fig:architecture}). Report-derived labels are mapped to a binary normal-versus-suspicious target, images are enhanced with contrast-limited adaptive histogram equalization (CLAHE), a DenseNet-121 with a CBAM after each dense block produces one logit, and the network is trained with weighted binary cross-entropy or focal loss under increasingly strong augmentation. Grad-CAM is used to inspect the trained models.

\subsection{Task and Labels}
Given a frontal chest radiograph $x$, the model outputs $\hat{p}=\sigma(f_\theta(x))$, the probability that the study is suspicious, where $f_\theta$ is the network and $\sigma$ the sigmoid function. CheXpert provides, for each finding, a positive, negative, uncertain or blank label. We follow the U-Ones policy~\cite{irvin2019chexpert} and set
\begin{equation}
y=\begin{cases}1 & \text{if any finding is positive or uncertain},\\ 0 & \text{otherwise},\end{cases}
\end{equation}
so that $y=1$ denotes a suspicious study. The rule uses the 13 observations other than \emph{No Finding}, including \emph{Support Devices}, so a radiograph whose only positive label is a support device counts as suspicious.

\subsection{Preprocessing}
Each grayscale image is enhanced with CLAHE with a clip limit of 2.0 and an $8\times8$ tile grid~\cite{zuiderveld1994clahe}, which raises local contrast in low-contrast regions such as the retrocardiac area. The result is replicated to three channels, resized to 256 pixels, cropped to $224\times224$ (randomly during training and centrally at evaluation) and normalized with the ImageNet statistics of the pretrained backbone.

\subsection{Network}
The backbone is an ImageNet-pretrained DenseNet-121, whose dense connectivity reuses features and eases gradient flow~\cite{huang2017densely}. A CBAM is inserted after each of the four dense blocks~\cite{woo2018cbam}. For a feature map $F\in\mathbb{R}^{C\times H\times W}$, the module computes
\begin{align}
M_c(F) &= \sigma\big(\mathrm{MLP}(\mathrm{AvgPool}(F))+\mathrm{MLP}(\mathrm{MaxPool}(F))\big), & F' &= M_c(F)\odot F,\\
M_s(F') &= \sigma\big(g^{7\times7}([\mathrm{AvgPool}_c(F');\mathrm{MaxPool}_c(F')])\big), & F'' &= M_s(F')\odot F',
\end{align}
where the shared MLP has reduction ratio $r=16$, $\mathrm{AvgPool}_c$ and $\mathrm{MaxPool}_c$ pool across channels, $g^{7\times7}$ is a $7\times7$ convolution, and $\odot$ denotes element-wise multiplication with broadcasting. Global average pooling and a fully connected layer then produce one logit.

\subsection{Losses}
With $p=\hat{p}$, the weighted binary cross-entropy is
\begin{equation}
\mathcal{L}_{\mathrm{WBCE}}=-\big(w_p\,y\log p+(1-y)\log(1-p)\big),
\end{equation}
where the positive weight $w_p=N_-/N_+=0.068$ is the ratio of normal to suspicious training images. Because suspicious studies form the majority, this weight reduces the influence of the suspicious class about fifteen-fold relative to the normal class. The focal loss~\cite{lin2017focal}
\begin{equation}
\mathcal{L}_{\mathrm{FL}}=-\alpha\,y\,(1-p)^{\gamma}\log p-(1-\alpha)(1-y)\,p^{\gamma}\log(1-p)
\end{equation}
down-weights well-classified examples through the focusing parameter $\gamma$ and balances the classes through $\alpha$, with $\alpha=0.25$ and $\gamma=2$. With these values, the suspicious class is weighted three times less than the normal class, a much weaker reweighting than that of the weighted loss.

\subsection{Training}
All models use Adam with an initial learning rate of $10^{-4}$, weight decay of $10^{-5}$, batch size 128 and cosine annealing to $10^{-6}$ over at most 30 epochs. Training stops early when the validation F1-score at threshold 0.5 has not improved for 5 epochs, and the checkpoint with the best validation F1-score is kept. The standard augmentation consists of random resized cropping with scale $[0.8,1]$, horizontal flipping with probability 0.5, rotation by up to $10^\circ$ and brightness and contrast jitter of 0.1. The strong-augmentation setting widens the crop scale to $[0.7,1]$, the rotation to $15^\circ$ and the jitter to 0.15, and adds translations of up to 5\%. The Mixup and CutMix setting additionally mixes every batch with either Mixup ($\alpha=0.4$) or CutMix ($\alpha=1.0$), chosen at random, and trains on the resulting soft targets~\cite{zhang2018mixup,yun2019cutmix}.

\section{Experiments}
\label{sec:experiments}

\subsection{Data and Protocol}
We use the frontal views of CheXpert v1.0-small~\cite{irvin2019chexpert}. The official training set is split at the patient level, stratified by patient label, into 162{,}127 training and 28{,}900 test images (15\% of patients held out), and the 202 frontal images of the official CheXpert validation set, whose labels come from radiologist annotation rather than from the report labeler, serve for validation. The test set contains 26{,}999 suspicious and 1{,}901 normal images (93.4\% suspicious), whereas the validation set contains 171 suspicious and 31 normal images (84.7\% suspicious). The validation set is used only for early stopping and checkpoint selection. Every configuration is trained with seeds 0, 42 and 100, and we report the mean and the population standard deviation over the three seeds.

\subsection{Configurations}
Table~\ref{tab:configs} lists the five configurations, each of which changes one component of its predecessor.

\begin{table}[t]
\centering
\small
\caption{Compared configurations. Each row changes one component of the row above it.}
\label{tab:configs}
\begin{tabular}{lcccc}
\toprule
Configuration & CBAM & Loss & Augmentation & Mixup + CutMix \\
\midrule
Baseline & -- & WBCE & standard & -- \\
CBAM-WBCE & \checkmark & WBCE & standard & -- \\
CBAM-Focal & \checkmark & focal & standard & -- \\
CBAM-Focal-StrongAug & \checkmark & focal & strong & -- \\
CBAM-Focal-StrongAug-Mix & \checkmark & focal & strong & \checkmark \\
\bottomrule
\end{tabular}
\end{table}

\subsection{Metrics}
The area under the ROC curve (AUC) measures ranking quality independently of the threshold. At the default threshold of 0.5 we report accuracy, precision, recall (sensitivity), specificity and F1-score for the suspicious class, together with balanced accuracy, the mean of sensitivity and specificity. Because suspicious studies form 93.4\% of the test set, accuracy, precision and F1-score mostly reflect behaviour on the majority class, whereas specificity and balanced accuracy reveal how the minority normal class is treated~\cite{saito2015precision}.

\subsection{Results}
\label{sec:results}

\begin{table}[t]
\centering
\small
\caption{Held-out test results (mean $\pm$ SD over three seeds; threshold 0.5 except AUC). Bal.\ acc.: balanced accuracy, the mean of recall and specificity.}
\label{tab:results}
\setlength{\tabcolsep}{3.2pt}
\resizebox{\textwidth}{!}{%
\begin{tabular}{lccccccc}
\toprule
Configuration & AUC & F1 & Accuracy & Precision & Recall & Specificity & Bal.\ acc. \\
\midrule
Baseline & 0.8839$\pm$0.0065 & 0.9095$\pm$0.0043 & 0.8424$\pm$0.0065 & \textbf{0.9805}$\pm$0.0019 & 0.8482$\pm$0.0088 & \textbf{0.7596}$\pm$0.0264 & \textbf{0.8039}$\pm$0.0088 \\
CBAM-WBCE & 0.8787$\pm$0.0084 & 0.9228$\pm$0.0132 & 0.8637$\pm$0.0214 & 0.9769$\pm$0.0035 & 0.8749$\pm$0.0265 & 0.7045$\pm$0.0546 & 0.7897$\pm$0.0154 \\
CBAM-Focal & 0.8805$\pm$0.0056 & 0.9576$\pm$0.0018 & 0.9212$\pm$0.0031 & 0.9625$\pm$0.0030 & 0.9529$\pm$0.0065 & 0.4717$\pm$0.0467 & 0.7123$\pm$0.0202 \\
CBAM-Focal-StrongAug & \textbf{0.8922}$\pm$0.0015 & \textbf{0.9614}$\pm$0.0019 & \textbf{0.9279}$\pm$0.0031 & 0.9612$\pm$0.0031 & 0.9616$\pm$0.0069 & 0.4484$\pm$0.0498 & 0.7050$\pm$0.0215 \\
CBAM-Focal-StrongAug-Mix & 0.8879$\pm$0.0132 & 0.9613$\pm$0.0017 & 0.9277$\pm$0.0029 & 0.9603$\pm$0.0048 & \textbf{0.9624}$\pm$0.0067 & 0.4343$\pm$0.0753 & 0.6984$\pm$0.0347 \\
\bottomrule
\end{tabular}}
\end{table}

Table~\ref{tab:results} reports the held-out test results, from which we draw four observations.

\paragraph{Attention alone does not improve ranking.} Adding CBAM to the baseline under the same weighted loss lowers the AUC from 0.8839 to 0.8787, a difference within one standard deviation of either model, while recall rises from 0.8482 to 0.8749 and specificity falls from 0.7596 to 0.7045. The attention modules therefore move the operating point slightly towards sensitivity without improving how well suspicious and normal studies are ranked.

\paragraph{Focal loss moves the operating point.} Replacing the weighted loss with focal loss changes the AUC by only $+0.0018$ but raises recall to 0.9529 and lowers specificity to 0.4717. F1-score and accuracy improve because the suspicious class dominates the test set, whereas balanced accuracy drops from 0.7897 to 0.7123. The decision threshold of 0.5 means something different under the two losses, and the large F1 gain reflects this difference rather than a better classifier. A plausible cause is the class weighting rather than the focusing term, since the weighted loss reduces the suspicious class about fifteen-fold and the focal loss with $\alpha=0.25$ only three-fold, which moves the decision boundary towards the suspicious class; we did not isolate the two effects.

\paragraph{Augmentation gives the only ranking gain.} Stronger augmentation yields the highest AUC, $0.8922\pm0.0015$, which is 0.0083 above the baseline and has the lowest variance across seeds. Adding Mixup and CutMix does not improve the AUC further and increases its standard deviation to 0.0132, so it makes training less reproducible. With three seeds we do not test these differences for significance, and the AUC improvement of the strong-augmentation model should be read as modest.

\begin{figure}[t]
\centering
\includegraphics[width=\textwidth]{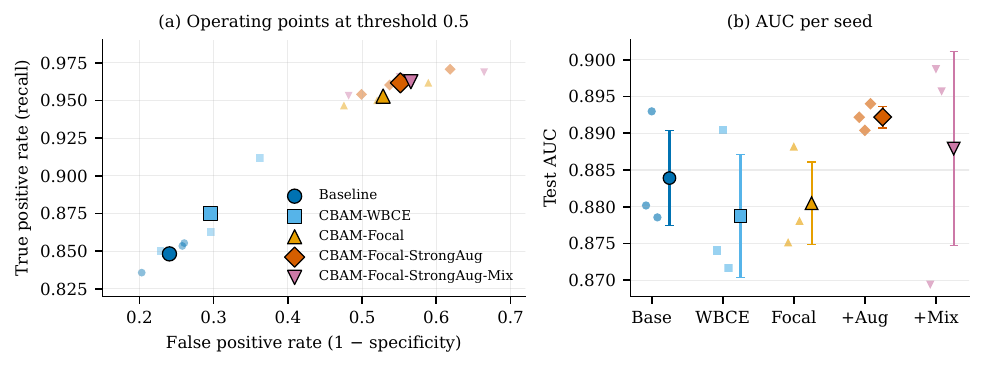}
\caption{Test results of every run. (a)~Operating points at threshold 0.5 in ROC space; small markers are individual seeds and large markers their means. (b)~AUC of each seed with the mean and population standard deviation reported in Table~\ref{tab:results}.}
\label{fig:roc}
\end{figure}

\paragraph{The triage trade-off in error counts.} Table~\ref{tab:errors} converts the mean recall and specificity into expected numbers of missed suspicious studies and of normal studies flagged for review on the test set. The focal-loss variants reduce the missed suspicious studies from about 4{,}100 to about 1{,}000 to 1{,}300, at the cost of flagging about 1{,}000 to 1{,}080 of the 1{,}901 normal studies instead of about 460. Fig.~\ref{fig:roc}(a) places each run at its operating point: the focal-loss variants sit higher and further right than the weighted-loss models, while Fig.~\ref{fig:roc}(b) shows that their AUCs overlap with those of the baseline across seeds. Since ranking quality is similar, we expect that lowering the threshold of the baseline would reach a comparable trade-off, which suggests that the operating point, more than the architecture, decides how many abnormal studies are missed. We did not run this threshold sweep.

\begin{table}[t]
\centering
\small
\caption{Expected errors on the test set at threshold 0.5, from the mean recall and specificity (26{,}999 suspicious and 1{,}901 normal images).}
\label{tab:errors}
\begin{tabular}{lcc}
\toprule
Configuration & Missed suspicious (FN) & Normal flagged (FP) \\
\midrule
Baseline & 4{,}098 & 457 \\
CBAM-WBCE & 3{,}378 & 562 \\
CBAM-Focal & 1{,}272 & 1{,}004 \\
CBAM-Focal-StrongAug & 1{,}037 & 1{,}049 \\
CBAM-Focal-StrongAug-Mix & 1{,}015 & 1{,}075 \\
\bottomrule
\end{tabular}
\end{table}

\paragraph{Validation and test differ.} The validation set is less imbalanced than the test set (84.7\% against 93.4\% suspicious) and contains only 31 normal images, so one misclassified normal image changes validation specificity by more than three points. In the training logs, validation AUC mostly lay between 0.91 and 0.96, above the test AUC of every model. Early stopping and checkpoint selection on validation F1 at a fixed threshold are therefore coarse, and they select operating points that do not transfer directly to the more imbalanced test distribution.

\subsection{Grad-CAM Analysis}
\label{sec:gradcam}
We inspect Grad-CAM maps at the last dense block for the baseline and the attention models (Appendix~\ref{app:gradcam}). In several suspicious studies, both kinds of model concentrate on the lung fields and the cardiac region, but in others the attention model highlights the shoulders, image corners or monitoring devices, and the baseline map is sometimes more compact. We do not observe a consistent improvement in anatomical grounding.

To probe the two branches of CBAM, we reload the CBAM-WBCE checkpoint and disable either the spatial or the channel attention at inference time. Because the model was trained with both branches, this analysis shows how the trained model depends on each branch rather than what a model trained with a single branch would learn. Disabling a branch often changes the prediction, including several normal studies that become suspicious, which indicates that the branches are not interchangeable in the trained network. Grad-CAM maps are known to localize chest X-ray findings worse than radiologists~\cite{saporta2022benchmarking}, and visual inspection of saliency maps alone can be misleading~\cite{adebayo2018sanity}, and the highlighting of devices is consistent with the shortcut behaviour reported for chest X-ray models~\cite{degrave2021shortcuts}. We therefore treat these maps as qualitative and make no quantitative localization claim.

\section{Discussion and Limitations}
\label{sec:discussion}

\paragraph{What the comparison shows.} In this setting, the components that change triage behaviour are the loss and the threshold, not the attention module. Focal loss produces a model that is far more willing to flag studies, which is valuable for triage if the additional referrals are acceptable, and the similar AUCs suggest that a comparable trade-off could be obtained by choosing the threshold of the baseline on held-out data. Strong augmentation gives a small improvement in ranking quality that is consistent across seeds. For triage, we recommend reporting AUC and a threshold chosen for a target sensitivity, together with the resulting specificity, rather than F1-score at a fixed threshold.

\paragraph{Verified scope.} The comparison covers five configurations, each trained with three seeds and evaluated on 28{,}900 held-out images from a patient-level split, with threshold-free and threshold-dependent metrics and with expected error counts.

\paragraph{Remaining limitations.} The U-Ones policy turns uncertain findings into positives, and the labelling rule counts support devices as suspicious, so the suspicious class partly reflects report uncertainty and the presence of devices rather than pathology, and the results may differ under other policies. The device rule also makes the highlighting of devices in the Grad-CAM maps a plausible shortcut. All experiments use CheXpert, so generalization to other institutions, such as those represented in ChestX-ray14 or MIMIC-CXR, is untested~\cite{wang2017chestxray8,johnson2019mimiccxr}. Three seeds do not support formal significance tests, we did not run paired tests on per-image predictions, and the error counts are derived from mean metrics. The validation set is small and differs in class balance from the test set. The branch analysis of CBAM disables modules at inference instead of retraining, and the Grad-CAM analysis is qualitative. We did not evaluate performance across patient subgroups, where aggregate metrics can hide failures~\cite{oakdenrayner2020hidden,seyyedkalantari2021underdiagnosis}.

\paragraph{Future work.} A threshold sweep reporting specificity at fixed sensitivities, retrained single-branch CBAM models, a comparison of uncertainty policies, external validation on MIMIC-CXR and subgroup analysis are the natural next steps.

\section{Conclusion}
\label{sec:conclusion}
We compared a DenseNet-121 baseline with four attention-augmented variants for binary chest X-ray triage on CheXpert. The focal-loss variants reduce missed suspicious studies substantially at the default threshold, but threshold-free analysis shows that this gain is largely a shift of the operating point: attention alone does not improve ranking quality, and stronger augmentation gives the only, modest, ranking gain. Together with the class-balance difference between the validation and test splits and the inconsistent Grad-CAM maps, these results argue for evaluating triage models with threshold-free metrics and explicit operating points.

\bibliographystyle{unsrtnat}
\bibliography{references}

\clearpage
\appendix

\section{Confusion Matrices}
\label{app:confusion}
\begin{figure}[h]
\centering
\begin{subfigure}[t]{0.3\textwidth}\includegraphics[width=\linewidth]{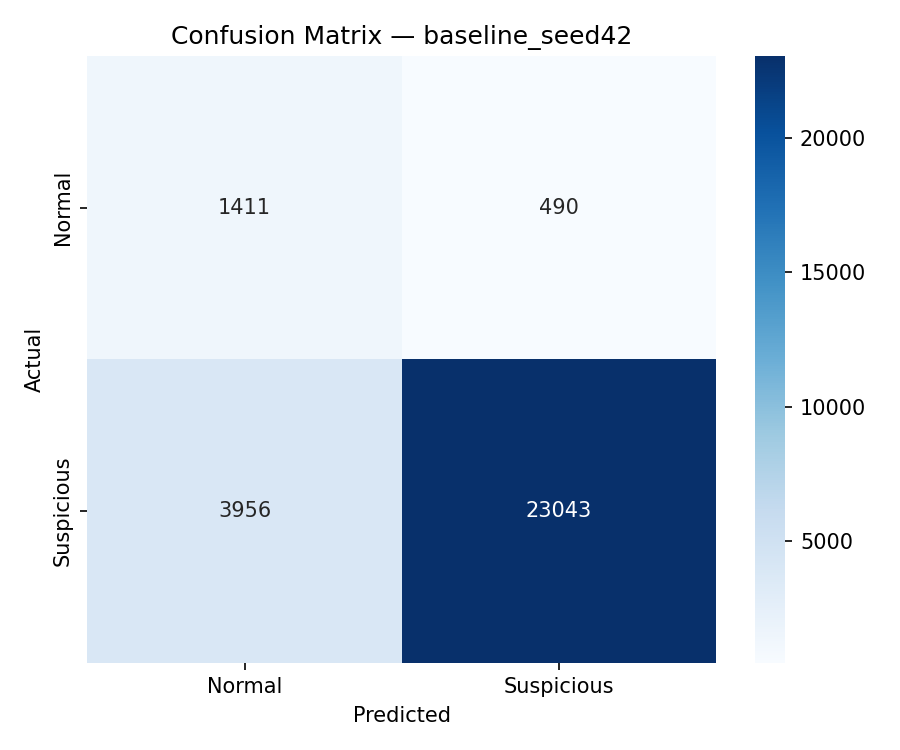}\caption{Baseline}\end{subfigure}\hfill
\begin{subfigure}[t]{0.3\textwidth}\includegraphics[width=\linewidth]{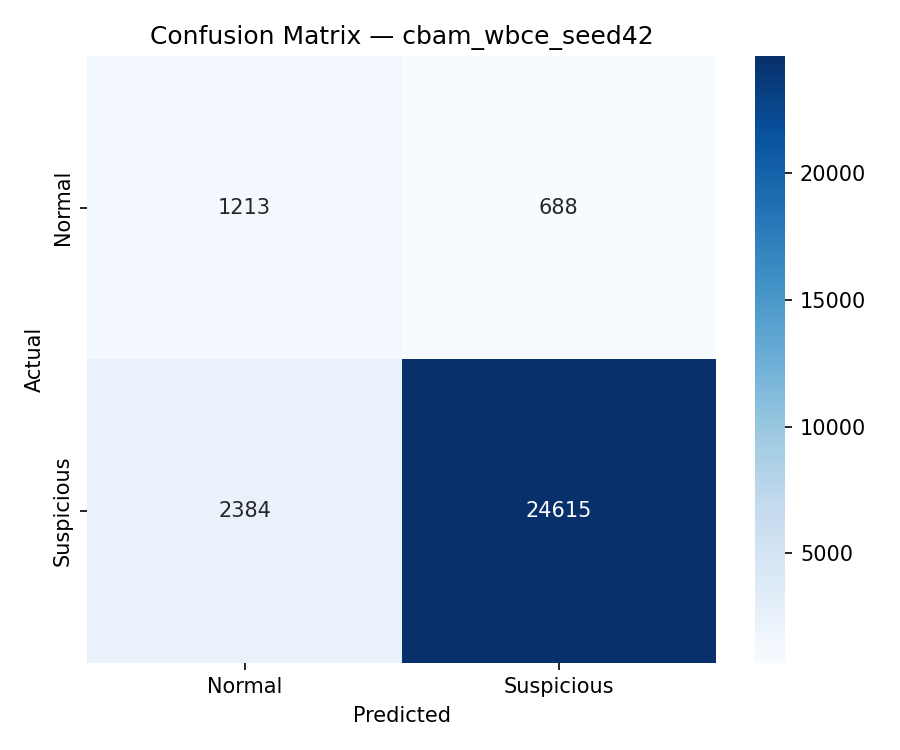}\caption{CBAM-WBCE}\end{subfigure}\hfill
\begin{subfigure}[t]{0.3\textwidth}\includegraphics[width=\linewidth]{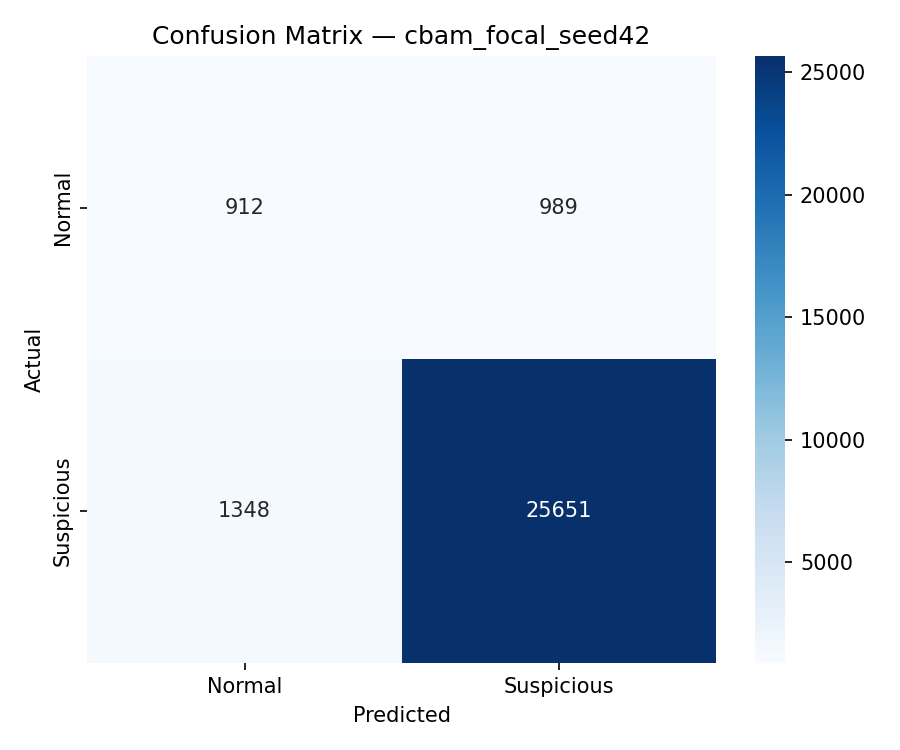}\caption{CBAM-Focal}\end{subfigure}\\[4pt]
\hspace*{0.17\textwidth}
\begin{subfigure}[t]{0.3\textwidth}\includegraphics[width=\linewidth]{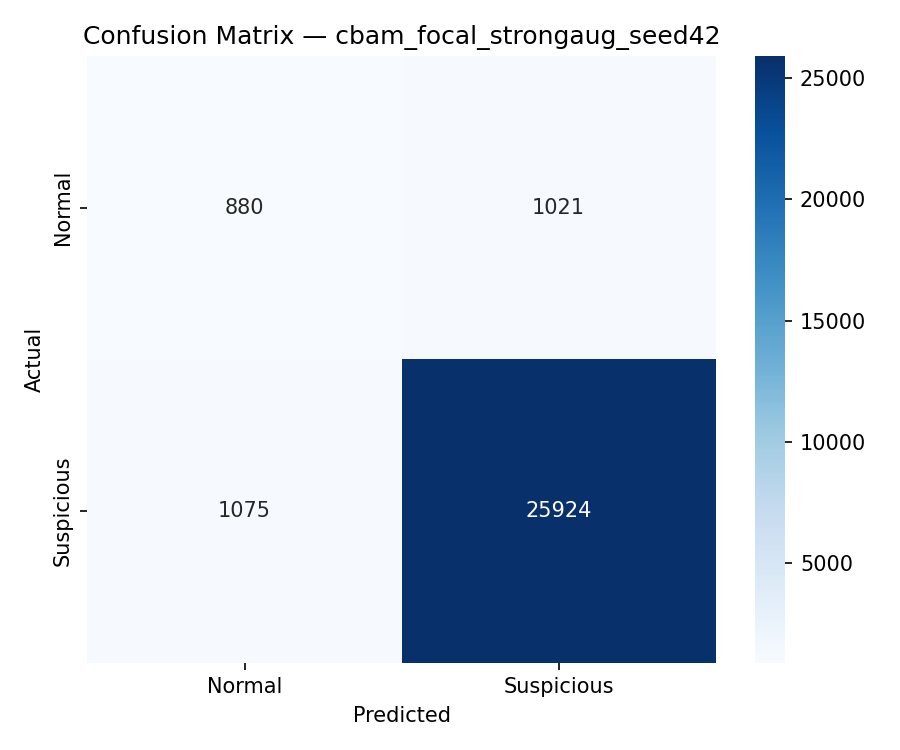}\caption{+StrongAug}\end{subfigure}\hfill
\begin{subfigure}[t]{0.3\textwidth}\includegraphics[width=\linewidth]{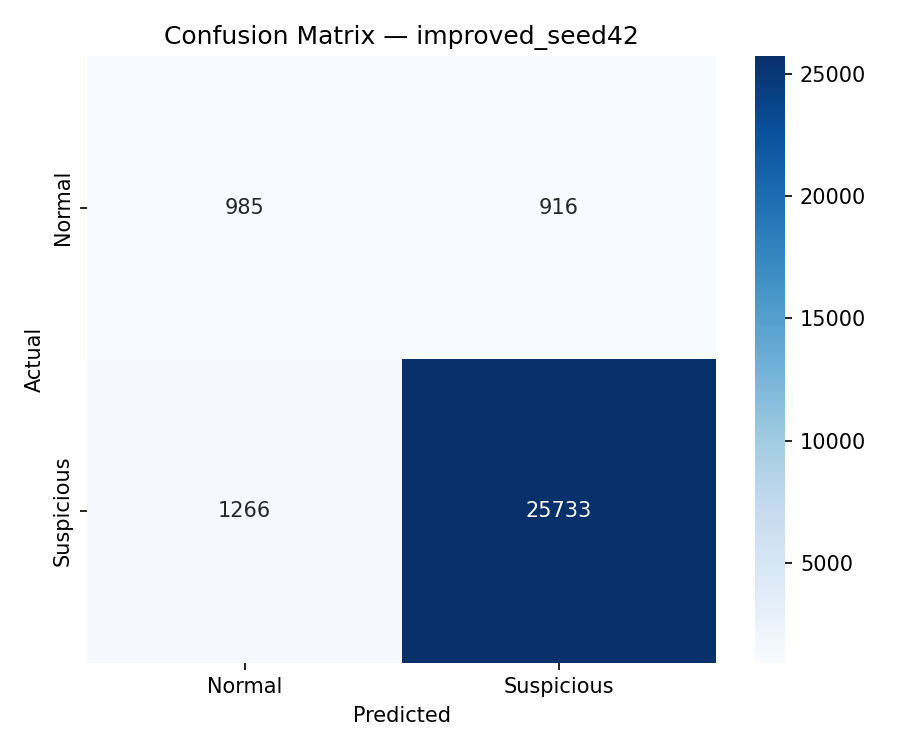}\caption{+Mix}\end{subfigure}
\caption{Test confusion matrices for seed 42 at threshold 0.5.}
\label{fig:confusion}
\end{figure}

\FloatBarrier
\section{Grad-CAM Examples}
\label{app:gradcam}
\begin{figure}[h]
\centering
\includegraphics[width=0.62\textwidth]{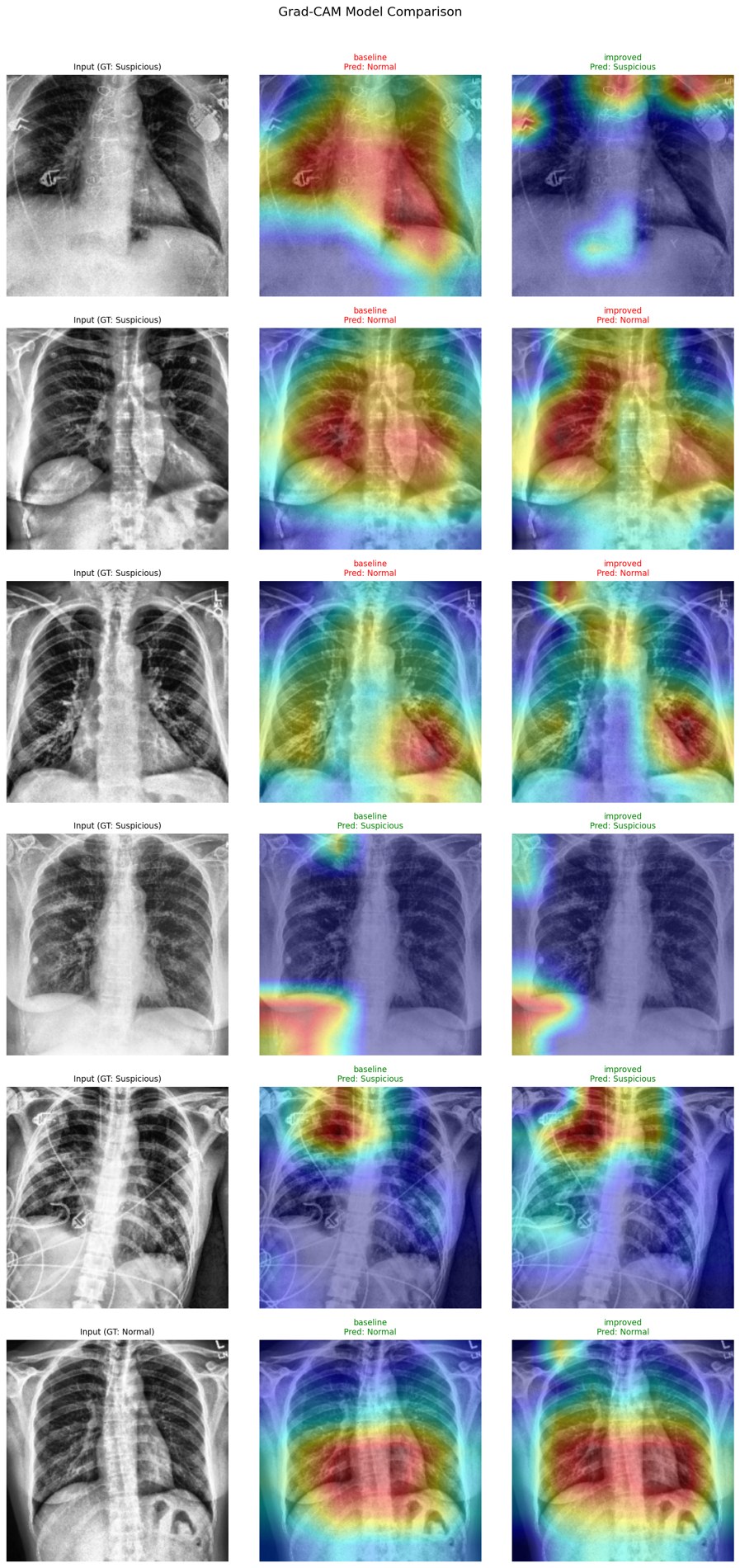}
\caption{Grad-CAM of the baseline and CBAM-Focal-StrongAug-Mix (labelled \texttt{improved}) on test images.}
\label{fig:gradcam}
\end{figure}

\begin{figure}[h]
\centering
\begin{subfigure}[t]{0.49\textwidth}\includegraphics[width=\linewidth]{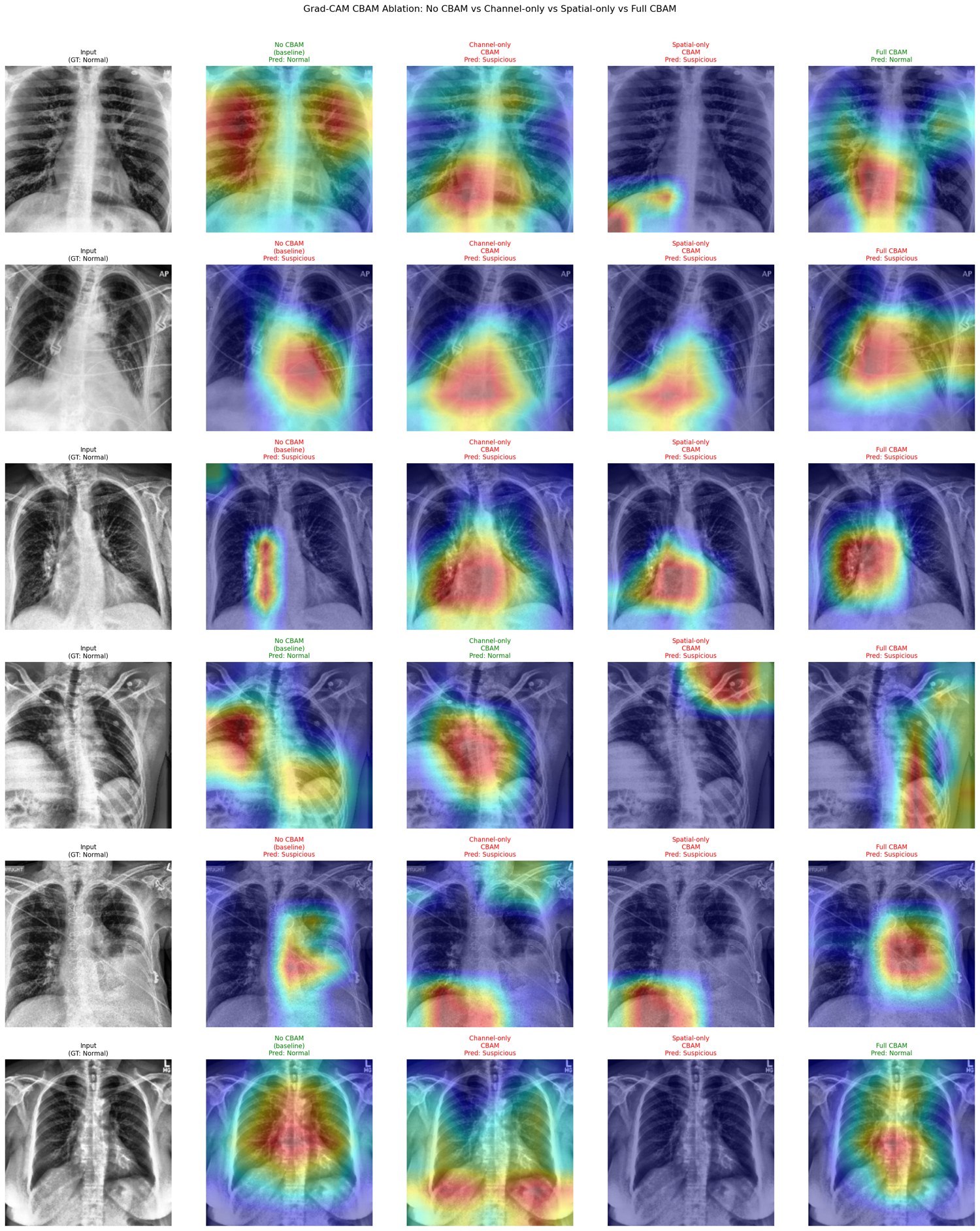}\caption{Normal studies}\end{subfigure}\hfill
\begin{subfigure}[t]{0.49\textwidth}\includegraphics[width=\linewidth]{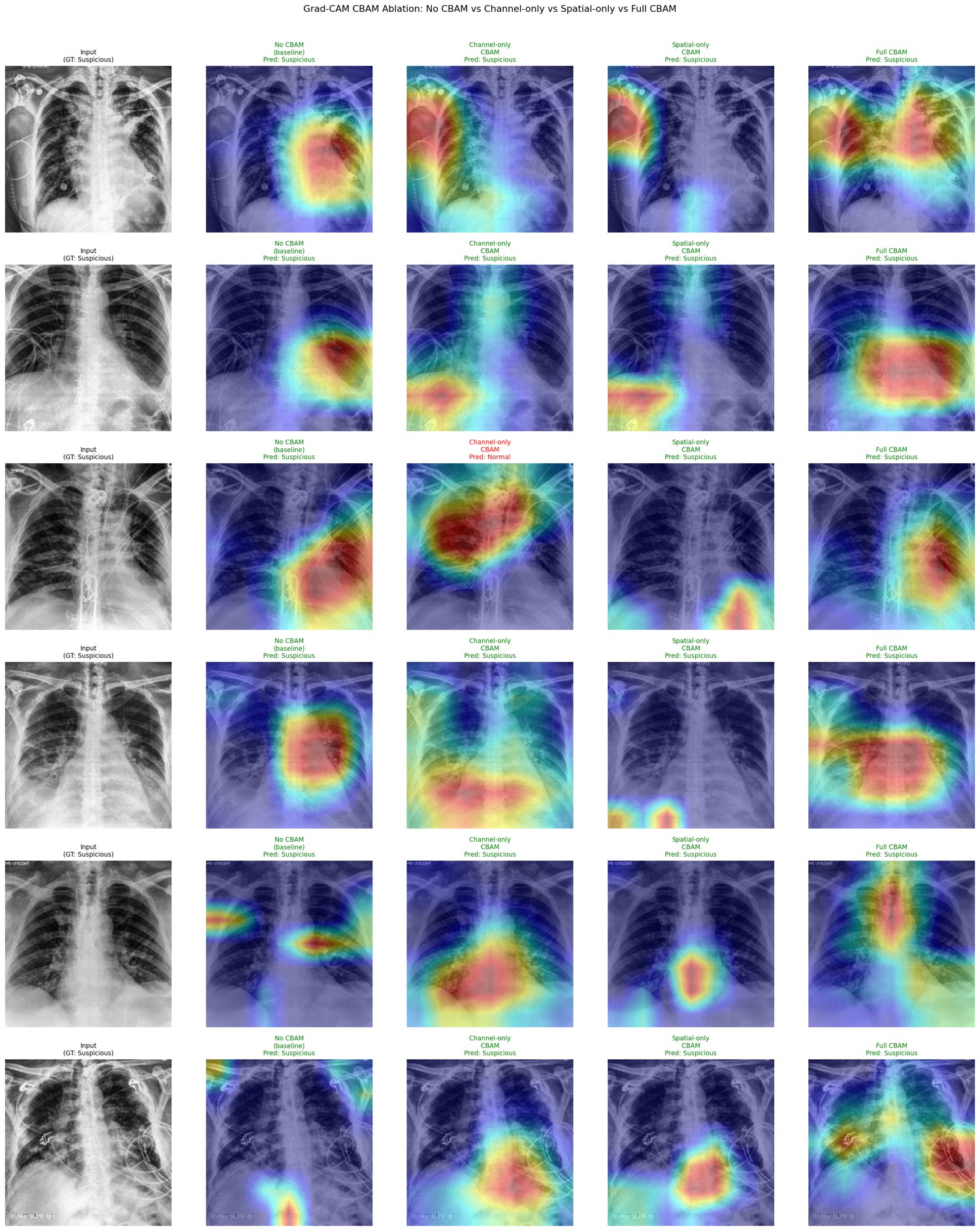}\caption{Suspicious studies}\end{subfigure}
\caption{Inference-time branch analysis of the CBAM-WBCE checkpoint: baseline, channel-only, spatial-only and full CBAM. Branches are disabled at inference, not retrained.}
\label{fig:branch}
\end{figure}

\end{document}